\documentclass[sigconf,nonacm]{acmart}
\usepackage{booktabs,multirow,graphicx,xspace,amsmath,adjustbox,enumitem,pifont,placeins}

\newcommand{\method}{\textsc{RuleCast}\xspace}
\newcommand{\semlm}{\textsc{RuleCast}-LM\xspace}
\newcommand{\semst}{\textsc{RuleCast}-Stat\xspace}
\newcommand{\sql}{\textsc{SQL}\xspace}
\newcommand{\cmark}{\ding{51}}

\newcommand{\prop}[1]{\textbf{\emph{#1}}}
\newtheorem{proposition}{Proposition}
\newtheorem{problem}{Informal Problem}

\setcopyright{none}
\begin{document}
\sloppy

\title{RuleCast: Translating Language-Model Judgments of Real-World Rules into Time Series Foundation Models}

\author{Xihao Piao}
\affiliation{\institution{SANKEN, The University of Osaka}\city{Osaka}\country{Japan}}
\email{park88@sanken.osaka-u.ac.jp}
\author{Zheng Chen}
\affiliation{\institution{SANKEN, The University of Osaka}\city{Osaka}\country{Japan}}
\email{chenz@sanken.osaka-u.ac.jp}
\author{Yasuko Matsubara}
\affiliation{\institution{SANKEN, The University of Osaka}\city{Osaka}\country{Japan}}
\email{yasuko@sanken.osaka-u.ac.jp}
\author{Yasushi Sakurai}
\affiliation{\institution{SANKEN, The University of Osaka}\city{Osaka}\country{Japan}}
\email{yasushi@sanken.osaka-u.ac.jp}
\renewcommand{\shortauthors}{Piao et al.}

\begin{abstract}
Reading a forecasting task, a language model can judge which rules of the real world govern it: a closed store sells
nothing, a running total never decreases, an electricity price moves with the published load forecast. Such judgments are
often right and sometimes wrong. A time series foundation model (TSFM) cannot be told them: it reads only numbers through a fixed interface, with no slot for a rule. How can we check such
judgments and translate them into the language of a frozen TSFM? The channel matters, and a rule sent through the
wrong channel, or a rule that is false, does real harm. We propose \method, which \emph{translates} these judgments (\emph{laws}) into the interface of a
frozen TSFM: it (1) drops every law that the task's own history refutes, (2) translates the rest by one of three generic
operators, projecting the output, re-representing the input, or adding the effect of a driving covariate, chosen per
model interface, and (3) keeps a translation only if it improves a backtest that ends before the forecast period. It needs
no training, at most one language-model call per task and model, and at most four backtest runs of the TSFM.
\method is \prop{Consistent}: wherever it translates, its forecasts obey the laws that the original TSFMs break (89\% of
their forecasts for closed-store days are not zero), and its projections provably never increase the quantile loss when the law
holds. It is \prop{Source-agnostic}: it improves all three TSFMs with laws from either of two open language models and with
laws from history statistics alone, and on 30 held-out tasks from other benchmarks it makes no task worse. It is \prop{Interface-aware}: its driver operator halves the error of two univariate TSFMs on
German electricity prices, to the level of a covariate-reading model. It is \prop{Reliable}: laws that raise the error by
19--42\% when applied as stated become a gain once checked and gated.
On the 100 tasks of fev-bench, the translations \method chooses from Qwen3-32B's laws beat the original on 36 of 41,
28 of 34 and 38 of 44 of the tasks they change (Chronos-2, TimesFM-2.5, TiRex), by up to 52\%; with any of the three
sources of laws they lower the average error over all 100 tasks by 0.8--0.9\%, 2.5--3.2\% and 1.0--2.3\%, and lift the univariate
TimesFM-2.5 above the covariate-reading Chronos-2 on the fev-bench leaderboard.
\end{abstract}

\maketitle

\section{Introduction}\label{sec:intro}

\begin{figure*}[t]
  \centering
  \includegraphics[width=\textwidth]{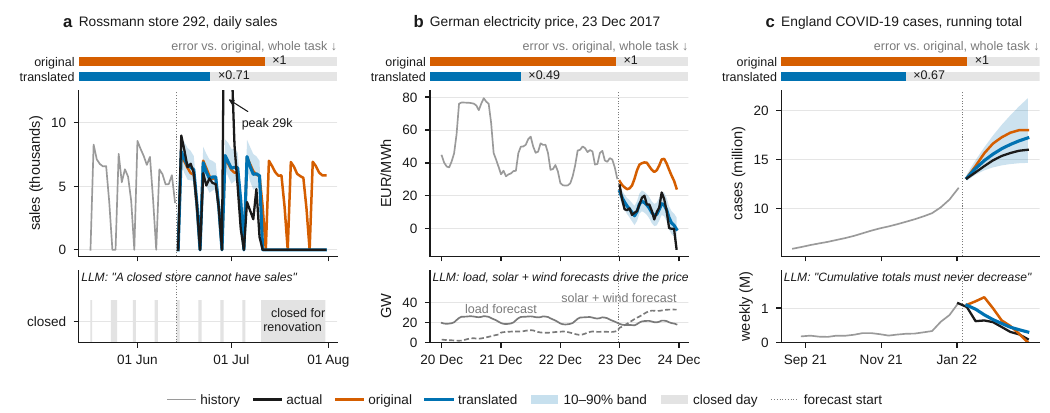}
  \caption{\textbf{\method is effective on real data: the same frozen TSFM, told the real-world rules, follows what it
  missed, and its error falls to $\times0.71$, $\times0.49$ and $\times0.67$.} TimesFM-2.5 (univariate) on three fev-bench tasks. Top: original forecast (vermilion) and the forecast
  translated by \method (blue, with its 10--90\% band); the bars above give the error ($\times$, original $=1$) over all evaluation windows of the
  task, relative to the original. Bottom, on the same time axis: the judgment of the language model (italic; quoted text
  is verbatim; (b) summarizes two driver judgments) and the data it refers to.
  (a) Closed days (grey) from the known \texttt{Open} column; \method forecasts zero on them.
  (b) The load and the solar-plus-wind forecasts, named as drivers; \method adds their effect, the original ignores them.
  (c) Weekly new cases; \method forecasts them instead of the total and adds them up.}
  \label{fig:atwork}
\end{figure*}

How much will Rossmann store 292 sell on a day it is closed for renovation? The store's \texttt{Open} column, known in
advance, says it is closed from mid-July 2015 to the end of the forecast; TimesFM-2.5~\cite{timesfm}, a state-of-the-art time series foundation
model (TSFM), forecasts about 6{,}000 on most of those days (Fig.~\ref{fig:atwork}a). What will the German day-ahead price be on 23 December
2017, when the published load forecast is low and the wind forecast is high? The same model forecasts 24--42\,EUR/MWh; the
price fell to below zero (Fig.~\ref{fig:atwork}b). How many COVID-19 cases will England have counted by February 2022, a
running total that can only grow by the number of new cases? (Fig.~\ref{fig:atwork}c.)

None of these answers is hidden. Each follows from a rule of the real world: a closed store sells nothing, a price
falls when cheap wind power floods the grid, a running total grows only by the new cases. A language model can judge
from the task's own column names which of these rules apply, though not always correctly, and most of them also show in the history (every past closed day had
zero sales). A TSFM, however, speaks another language: numbers through a fixed interface, a context window and, for some
models, covariates, with no slot for a rule. So the questions this paper asks are: \emph{how can we translate a real-world
rule, stated in words, into the language of a frozen TSFM? Through which part of its interface? And how do we keep a false
rule from doing harm?}

We study this as a \emph{translation} problem. We call a real-world rule about a task a \emph{law}. A law is a sentence
(``a closed store cannot have sales''); a TSFM accepts a context and returns quantiles. Between the two there are several channels, and they are not interchangeable: the same
rewrite ``a holiday behaves like a Sunday'' cuts the holiday error of TimesFM-2.5 by 89\% and multiplies that of Chronos-2
by 8.5, because Chronos-2 already reads the closure from a covariate (\S\ref{sec:q2}). Getting the channel right matters
more than getting the law. Informally, the problem is:

\begin{problem}[Translating laws]\label{prob:informal}
\textbf{Given} a forecasting task (its name, frequency, column names, known covariates and history), a frozen TSFM with a
fixed interface, and candidate laws (real-world rules), stated by a language model or read off the history,
\textbf{Find} a translation of each law into the model's interface,
\textbf{Report} a forecast that obeys the laws, together with the laws used, refuted and rejected,
automatically, with no task-specific rules and no training.
\end{problem}

\paragraph{Preview of our results.}
Figure~\ref{fig:atwork} shows the output of \method on three tasks of fev-bench~\cite{fevbench}, with laws stated by an
open language model.
In (a), the language model states that ``a closed store cannot have sales''; the history agrees (every past closed day has
zero sales), so \method forecasts zero on the closed days, and the task error falls by 29\%.
In (b), it names the load forecast and the solar-plus-wind forecast as drivers of the price; \method fits their effect on
the context, lets the TSFM forecast what is left, and adds the effect back. The forecast follows the price down on the
windy pre-Christmas Saturday, and the error over the task halves (0.49 of the original).
In (c), it states that ``cumulative totals must never decrease''; \method has the TSFM forecast the weekly increments
instead and sums them (error 0.67 of the original). Each of these translations was chosen on backtest windows that end
before the forecast period; on tasks where no translation passed, the forecast stays the original. The gain comes from the
translation, so \method works with any source of laws; a language model adds a readable reason for every change and laws
that are more often true (\S\ref{sec:q4}).

\paragraph{Contributions.} We propose \method, a framework that checks a language model's judgments of real-world rules and translates them into the language of a frozen
TSFM: it checks each law on the history, translates it by one of three generic operators chosen per model interface, and
gates it on a backtest (Fig.~\ref{fig:pipeline}). \method has the following properties:
\begin{enumerate}[leftmargin=*,nosep]
  \item \prop{Consistent}: wherever \method translates, the forecast obeys the laws; the original TSFMs let running totals
  decrease on 35\% of steps and forecast sales for 89\% of closed-store days. A projection never increases the quantile
  loss when the law holds; in our development rounds, none of the 178{,}330 fev-bench forecasts and 2{,}110 hold-out
  forecasts that projections changed became worse (\S\ref{sec:q1}).
  \item \prop{Source-agnostic}: \method takes its laws from an open language model in one call per task (\semlm) or from
  statistics of the history alone (\semst). Laws from two open language models and from history statistics all improve
  all three TSFMs, on fev-bench and, without making any task worse, on 30 held-out tasks from other benchmarks, with no
  task-specific rule, no training, and at most one language-model call and four backtest runs of the TSFM per task and model
  (\S\ref{sec:q4}).
  \item \prop{Interface-aware}: the same law is delivered through the channel each model can use. Through the driver
  operator, univariate TSFMs halve their error on German prices and reach the level of a model that reads covariates
  (\S\ref{sec:q2}).
  \item \prop{Reliable}: laws are often wrong or unstable. Applied as stated, a language model's output laws raise
  the error by 19--42\%; the history check and the gate turn them into a gain on all three models, and absorb the sampling
  variance of a language model: every one of eight samples ends below the original (\S\ref{sec:q3}).
\end{enumerate}
On fev-bench, \method lowers the error of all three TSFMs, by up to 52\% on single tasks, and lifts the univariate
TimesFM-2.5 above the covariate-reading Chronos-2 on the leaderboard (\S\ref{sec:q4}). Every component of \method answers a
failure of a simpler design, which we report as design rules (\S\ref{sec:atwork}). The laws, prompts and code will be
released.

\section{Related Work}\label{sec:related}

\begin{table}[t]
  \caption{Capabilities of related approaches. Only \method meets all four properties with a frozen TSFM, with laws from a
  language model or from history statistics alone. Columns: LLM forecasts~\cite{llmtime,timellm,cik}; text-conditioned
  forecasters~\cite{li2026tess,li2026tats,wang2025chattime}; TSFMs that read covariates~\cite{chronos2,arango2025chronosx};
  agent search~\cite{liu2026timersi,timecopilot,tsci}; reconciliation~\cite{reconciliation,panagiotelis2021}.}
  \label{tab:capability}
  \small
  \begin{adjustbox}{max width=\columnwidth}
  \begin{tabular}{@{}lcccccc@{}}
    \toprule
    & \rotatebox{70}{LLM forecasts} & \rotatebox{70}{Text-conditioned} & \rotatebox{70}{TSFM + covariates} & \rotatebox{70}{Agent search} & \rotatebox{70}{Reconciliation} & \rotatebox{70}{\method} \\
    \midrule
    Frozen TSFM, no training & -- & -- & \cmark & -- & \cmark & \cmark \\
    Open local LLM, one call per task & -- & -- & -- & -- & -- & \cmark \\
    No task-specific code or rules & \cmark & \cmark & \cmark & -- & -- & \cmark \\
    \prop{Consistent} (guarantee under a true law) & -- & -- & -- & -- & \cmark & \cmark \\
    \prop{Source-agnostic} (LLM or statistics) & -- & -- & -- & -- & partly & \cmark \\
    \prop{Interface-aware} (channel chosen per model) & -- & -- & -- & -- & -- & \cmark \\
    \prop{Reliable} (refuted by history, gated) & -- & partly & -- & partly & -- & \cmark \\
    \bottomrule
  \end{tabular}
  \end{adjustbox}
\end{table}

Table~\ref{tab:capability} summarizes the closest lines of work. We group them by what the language model does and how its
output reaches the forecaster.

\paragraph{Time series foundation models.}
Chronos~\cite{chronos}, Chronos-2~\cite{chronos2}, ChronosX~\cite{arango2025chronosx}, TimesFM~\cite{timesfm},
Moirai~\cite{moirai,moirai2} and TiRex~\cite{tirex} forecast zero-shot from a context window; some read covariates, as
trained models such as TimeXer~\cite{wang2024timexer} do. We take their interfaces as given and ask how external knowledge
should reach them. A covariate interface learns the meaning of a covariate only from co-occurrence in the context; whether
it helps depends on the model (\S\ref{sec:q2}).

\paragraph{Language models as forecasters.}
LLMTime~\cite{llmtime} serializes the series as digits and lets a language model continue it; Time-LLM~\cite{timellm} and
GPT4TS~\cite{zhou2023onefitsall} reprogram or fine-tune a language model as the forecasting backbone. Removing the language
model from such backbones often does not hurt~\cite{tan2024useful}. In \method the language model never produces numbers
and is never trained; it states typed facts, and a deterministic operator hands them to the TSFM.

\paragraph{Text-conditioned forecasting.}
Time-MMD~\cite{timemmd} and Context is Key~\cite{cik} pair series with text and test whether models use it;
ChatTime~\cite{wang2025chattime} and TaTS~\cite{li2026tats} train models that read both. Text helps mainly when it carries
information the series does not and the time series model is weak~\cite{zhang2026multimodality}.
TESS~\cite{li2026tess} is the closest in spirit: a frozen language model reads news aligned with each window and maps it
to categorical \emph{temporal primitives} (mean shift, volatility, shape, lag), which enter a PatchTST as learned prefix
embeddings, weighted by a gate trained to predict whether each primitive matches the future window. TESS and \method differ
in four ways.
(1)~\emph{What the language model reads}: event text per window in TESS; the task description (name, columns, known
covariates) once per task in \method, with no text about the forecast period.
(2)~\emph{What it states}: a soft hint about how the next window will move, which only the future can confirm; versus a law,
a real-world rule (a bound, a running total, a closed-day rule, a driver), which the history can refute before use.
(3)~\emph{How it reaches the forecaster}: a learned embedding inside a model trained end to end; versus three
deterministic operators on the input or output of a frozen TSFM, chosen per interface, with nothing trained.
(4)~\emph{What is guaranteed}: nothing about the output; versus projected forecasts that satisfy the kept laws and a
quantile loss that cannot increase when the law holds (Proposition~\ref{prop:proj}).
The two are complementary: TESS uses news that \method does not read, and \method uses definitions that news does not state.

\paragraph{Language models around frozen TSFMs.}
TimeCopilot~\cite{timecopilot} and TSci~\cite{tsci} let language-model agents choose among models and pipelines.
The current leader of fev-bench, TimeRSI~\cite{liu2026timersi}, has a closed-API agent write and revise task-specific
forecasting programs around a TSFM, keeping each change that improves a backtest, at about 740 times the runtime of the
plain TSFM. One of its programs sets all quantiles to zero on holidays when most past holidays were zero: a law found by code
search, which \method states and checks with one generic rule for every task, at the cost of one call. PostTime~\cite{liu2026posttime}
post-trains a small language model to revise TimesFM-2.5's forecast numbers, and ELF~\cite{lee2025elf} learns a lightweight online
residual correction of a frozen TSFM; both learn the correction from data rather than state it. Three recent preprints keep
both models frozen~\cite{kwon2026judgecast,nguyen2026lafp,liao2026lastmile}; each uses a single channel (an additive
adjustment, a choice among sampled paths, or agent edits of the output). \method asks a different question: which channel,
and in what form, a language model's general knowledge should take to reach a frozen TSFM safely.

\paragraph{Judgmental adjustment of statistical forecasts.}
In practice, planners adjust model forecasts with what they know. Field studies find that such adjustments improve accuracy
when they bring information the model lacks, and hurt when they re-add effects the model already
captures~\cite{fildes2009effective,khosrowabadi2022ai}; restricting adjusters by the size of their edits
backfires~\cite{goodwin2011restrictiveness}. \method puts a language model in the planner's place and takes both lessons:
it delivers a judgment through the channel the model does not already read (\S\ref{sec:q2}), and it restricts judgments by
type and evidence (history check, gate), not by size. Rule-based forecasting~\cite{collopy1992rule} encodes forecasting expertise as
fixed rules that weight extrapolation methods by features of the series; the rules in \method are instead rules of the
real world about one task, stated by a language model, and they act on a frozen TSFM's interface.

\paragraph{Constraints, projection and checks on stated knowledge.}
Projecting forecasts onto feasible sets is standard in forecast reconciliation~\cite{reconciliation,nonnegrecon}, and prior
knowledge is routinely built into learning systems~\cite{vonrueden2023informed}; in both, the constraints are given by the
modeller. Proposition~\ref{prop:proj} is the one-dimensional, pinball-loss instance of the fact that projecting onto a
closed convex set that contains the truth does not increase the distance to it~\cite[Thm.~3.1]{panagiotelis2021}; monotone
rearrangement of crossing quantiles has a related guarantee~\cite{rearrangement}. \method turns this
guarantee into a design rule: it decides which translations are safe whenever the law is true, and the history check and
the gate handle the laws that are not. Language models have been used to elicit priors~\cite{capstick2025autoelicit}
and to write features that are kept only if validation improves~\cite{hollmann2023caafe}, the same keep-if-better logic as
our gate. Sampling several answers and voting~\cite{selfconsistency} checks a judgment against the model itself; our history
check, specific to forecasting, checks it against the data: a judgment that the history can refute is refuted by the
history.

\section{Problem Formulation}\label{sec:problem}

\paragraph{The forecaster.} A TSFM is a black box $f$ with a fixed interface. It reads a context $x_{1:T}$ and, if its
interface allows, known covariates $z$, and returns quantiles $q_{T+1:T+H}$ at levels $\tau\in\mathcal T$. In their
official fev-bench configurations, Chronos-2 reads covariates, while TimesFM-2.5 and TiRex are univariate. We never
change $f$.

\paragraph{The law.} A law $J$ is a typed statement of a real-world rule about one target column; we also call it a
\emph{judgment} when a language model states it. It may come from any source; we use a language model and statistics of
the history. We use four types; a language model adds a short reason and a label saying whether the law holds \emph{by
definition} of the quantity or only \emph{typically}:
\begin{itemize}[leftmargin=*,nosep]
  \item \emph{bound}: $y_t\ge a$ or $y_t\le b$ (sales are non-negative), or $y_t$ is an integer (a count of people);
  \item \emph{rule}: a known covariate fixes the value (\texttt{Open}$\,=0\Rightarrow$ sales $=0$);
  \item \emph{monotone}: the series never decreases (a running total);
  \item \emph{driver}: a known future covariate drives the target (a load forecast drives the electricity price).
\end{itemize}

\paragraph{The translation.} A translation is a pair $T=(\varphi,\psi)$ that rewrites the input and the output of $f$:
\begin{equation}
  \hat y=\psi\big(f(\varphi(x,z))\big).
\end{equation}
Given $f$ and a set of judgments, the task is to choose $T$. We use three generic operators:
\emph{project} ($\varphi$ is the identity, $\psi$ maps each quantile into the set the law allows), \emph{re-represent}
($\varphi$ hands the model a different variable, $\psi$ maps it back) and \emph{drive} ($\varphi$ removes the part of the
target explained by a covariate, $\psi$ adds it back).

\begin{proposition}\label{prop:proj}
Let $\rho_\tau(u)=u(\tau-\mathbb 1[u<0])$ be the pinball loss and $S=[a,b]$ an interval, possibly unbounded.
If $y\in S$, then for every quantile forecast $q$ and every $\tau\in(0,1)$,
$\rho_\tau\big(y-\Pi_S(q)\big)\le\rho_\tau(y-q)$, where $\Pi_S(q)=\min(\max(q,a),b)$.
\end{proposition}
\begin{proof}
As a function of $q$, $\rho_\tau(y-q)$ decreases for $q<y$ and increases for $q>y$. If $q\in S$ nothing changes. If
$q<a\le y$, then $q<\Pi_S(q)=a\le y$ and the loss does not increase; the case $q>b\ge y$ is symmetric.
\end{proof}
The scaled quantile loss (\sql) of fev-bench averages $\rho_\tau$ over levels and steps and divides by a scale computed
from the history only, so the proposition carries over to \sql. Clipping at a bound, setting a ruled step to its value and $\max(q,\text{last value})$ for a monotone series are
all projections of this kind. Rounding to an integer is not (it can move a quantile away from the truth), nor is a running
maximum along the horizon, nor are re-representing and driving. \method still uses rounding and the running maximum,
because they make the forecast obey the law (integer values; a total that never decreases), but their effect on accuracy has
no guarantee and is left to the gate.

\section{\method}\label{sec:method}

\begin{figure*}[t]
  \centering
  \includegraphics[width=\textwidth]{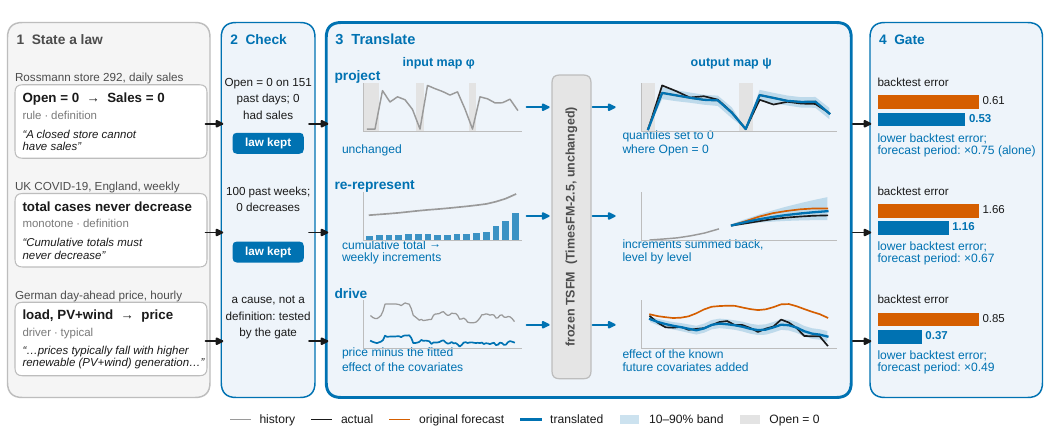}
  \caption{\textbf{\method translates a law into the interface of a frozen TSFM, through one of three operators.} Each row
  is one operator on a real fev-bench task with TimesFM-2.5. (1) A law, its type and label, and the language model's
  reason (quoted verbatim). (2) It is checked on the history: none of the 151 past closed days had sales; the running total never decreased in
  100 weeks; drivers, being causal, go to the gate. (3) The translation: an input map $\varphi$ changes what the frozen TSFM
  reads, and an output map $\psi$ turns its quantiles back into a forecast that obeys the law. \emph{Project} sets the
  quantiles to zero on known closed days; \emph{re-represent} hands the model weekly increments and sums them back;
  \emph{drive} removes the ridge effect of the known covariates (load and PV+wind forecasts) and adds their future effect back.
  (4) The gate compares each candidate with the original on backtest windows before the forecast period and keeps the
  best; here each beats the original, with forecast errors of $\times0.75$, $\times0.67$ and $\times0.49$ of it (on Rossmann
  the gate picks masking plus projection, $\times0.71$). Lines: medians; band: 10--90\% of the translated
  forecast; The frozen TSFM (thin grey bar)
  is the same in all rows and is never changed.}
  \label{fig:pipeline}
\end{figure*}

Figure~\ref{fig:pipeline} shows the four steps. None of them contains a rule written for a task. Step 1 is pluggable;
steps 2--4, the translation, are the core of \method and are the same whatever states the laws.

\paragraph{Step 1: state the laws.} We use two sources.
\emph{\semlm} makes one greedy call per task and model to Qwen3-32B~\cite{qwen3}, served locally with vLLM~\cite{vllm}. The prompt (Appendix~\ref{app:prompt}) says that the forecaster is frozen and already learns scale, trend
and seasonality, and asks only for constraints on the future that it may violate because it does not know what the numbers
mean, each labelled \emph{definition} or \emph{typical}. It gives the task metadata (name, frequency, column names, known
covariates and the values of categorical covariates), a summary of the history (quantiles over series; per column the
minimum, maximum, share of negative values, zeros and decreasing steps, and whether all values are integers) and the model's
recent errors. It never shows raw values or dates. The language model answers in prose and then in JSON; the reasons quoted in
Fig.~\ref{fig:atwork} are from these answers.
\emph{\semst} needs no language model: it reads the same law types off the history before the first forecast date
(a bound where the history never crossed it, rounding where it is all integers, ``never decreases'' where it never
decreased, closed-state rules a known covariate always obeyed) and names every known covariate a driver
(Appendix~\ref{app:control}).

\paragraph{Step 2: check on history.} Bounds, rules and monotone judgments are checked per target column against the whole
history before the first forecast and dropped if more than 0.5\% of the history violates them; an integer judgment is
dropped unless every past value is an integer. Only \emph{definition} judgments are projected: the history removes the laws it refutes, the label removes the
laws that hold only typically, and the gate handles the rest.
Drivers are causal rather than definitional, so a driver is kept with either label and left to the gate.

\paragraph{Step 3: translate.} Each surviving judgment maps to one operator:
\begin{itemize}[leftmargin=*,nosep]
  \item \emph{project} the output onto bounds, rule values and $\max(q,\text{last})$ (Prop.~\ref{prop:proj}); then, for a
  monotone law, take the running maximum along the horizon, and for an integer law round to integers, so that every
  quantile obeys the law (these two steps are not projections);
  \item \emph{re-represent} the input: a monotone series is forecast as its increments, whose quantiles are summed level by
  level or as independent increments (two candidates); for a rule, the ruled history steps are masked so that the model forecasts only the regular steps;
  \item \emph{drive}: per series and window, a closed-form ridge regression ($\lambda=1$, standardized covariates) of the
  target on the named covariates over the context; the TSFM forecasts the residual, and the fitted effect of the known
  future covariates is added to every quantile. Nothing is fit across series or tasks.
\end{itemize}
Projections are applied after every other operator. As a safety guard, a series falls back to the original forecast if its
translated quantiles leave the range $[\min-3r,\max+3r]$, where $\min$, $\max$ and $r=\max-\min$ are those of its history. The candidates of a task are thus the original forecast, the
projection, each re-representation and the driver, each followed by the projection.

\paragraph{Step 4: gate.} Each candidate is scored on backtest windows: three windows (two if the history is too short),
one horizon apart, the last ending at the first official forecast date; the
one with the lowest backtest error is used, and ties go to the original forecast. The official windows are never used for
any choice.

\paragraph{Cost.} At most one language-model call per task and model, and at most four extra TSFM runs on the backtest
windows.
The judgments are stored as JSON and can be read, edited or replaced by those of another language model.

\section{Experiments}\label{sec:exp}

We answer four questions:
\begin{itemize}[leftmargin=*,nosep]
  \item[Q1] \prop{Accuracy}: how much does \method lower the error of state-of-the-art TSFMs?
  \item[Q2] \prop{Consistency}: do translated forecasts obey the laws, and is obeying them ever costly?
  \item[Q3] \prop{Interface}: why does the channel matter, and what does the driver give univariate models?
  \item[Q4] \prop{Reliability}: what happens when the laws are wrong or unstable?
\end{itemize}

\paragraph{Setup.} fev-bench 0.8.0~\cite{fevbench}: 100 tasks from energy, retail, health, mobility, economics and other
domains, all native (we do not truncate, resample or select series), with official windows and horizons and the scaled
quantile loss (\sql) at levels $0.1,\dots,0.9$. TSFMs: Chronos-2~\cite{chronos2}, TimesFM-2.5~\cite{timesfm} and
TiRex~\cite{tirex}, through their official fev-bench wrappers (Appendix~\ref{app:impl}). The \emph{error ratio} of a task is the mean \sql of a forecast divided by that of the same model's
original forecast; the \emph{error change} is its geometric mean over tasks. We count tasks better or worse by more than
2\%. The official windows of the final \method were scored once. The analyses behind Fig.~\ref{fig:projection}b,
\ref{fig:channels}, \ref{fig:interface}a and \ref{fig:variance} come from our development rounds (Appendix~\ref{app:dev}).

\subsection{Q1: Accuracy}\label{sec:q4}

\begin{table}[t]
  \caption{\textbf{\method lowers the error of all three TSFMs, with laws from any of three sources.} fev-bench, 100 tasks,
  official windows: error change against the same model's original forecast; ``$b$/$w$'': tasks better / worse by more
  than 2\%; leaderboard skill score (47 official models, Seasonal Naive baseline; higher is better). Within each source,
  each row adds operators to the one above, and the gate chooses among them per task. For the second language model, only the full method is shown.}
  \label{tab:accuracy}
  \small
  \begin{adjustbox}{max width=\columnwidth}
  \begin{tabular}{@{}lccc@{}}
    \toprule
    & Chronos-2 & TimesFM-2.5 & TiRex \\
    \midrule
    original, skill score & 0.4728 & 0.4668 & 0.4268 \\
    \midrule
    \multicolumn{4}{@{}l}{\emph{laws from a language model, Qwen3-32B (\semlm)}} \\
    project + round & $-0.64\%$; 7/0 & $-0.63\%$; 6/0 & $-0.49\%$; 7/1 \\
    + re-represent & $-0.76\%$; 7/1 & $-1.18\%$; 6/0 & $-0.75\%$; 6/2 \\
    + drive & $\mathbf{-0.77\%}$; 8/1 & $\mathbf{-2.49\%}$; 11/2 & $\mathbf{-1.41\%}$; 10/5 \\
    skill score & 0.4769 & 0.4801 & 0.4349 \\
    \midrule
    \multicolumn{4}{@{}l}{\emph{laws from a second language model (gpt-oss-120b)}} \\
    all operators & $\mathbf{-0.85\%}$; 8/1 & $\mathbf{-2.76\%}$; 11/3 & $\mathbf{-1.02\%}$; 8/4 \\
    skill score & 0.4773 & 0.4815 & 0.4327 \\
    \midrule
    \multicolumn{4}{@{}l}{\emph{laws from history statistics (\semst)}} \\
    project + round & $-0.64\%$; 6/0 & $-0.63\%$; 6/0 & $-0.37\%$; 7/2 \\
    + re-represent & $-0.69\%$; 6/1 & $-1.18\%$; 6/0 & $-0.63\%$; 6/3 \\
    + drive & $\mathbf{-0.89\%}$; 9/1 & $\mathbf{-3.15\%}$; 12/2 & $\mathbf{-2.33\%}$; 11/6 \\
    skill score & \textbf{0.4775} & \textbf{0.4836} & \textbf{0.4402} \\
    \bottomrule
  \end{tabular}
  \end{adjustbox}
\end{table}

\begin{figure*}[t]
  \centering
  \includegraphics[width=\textwidth]{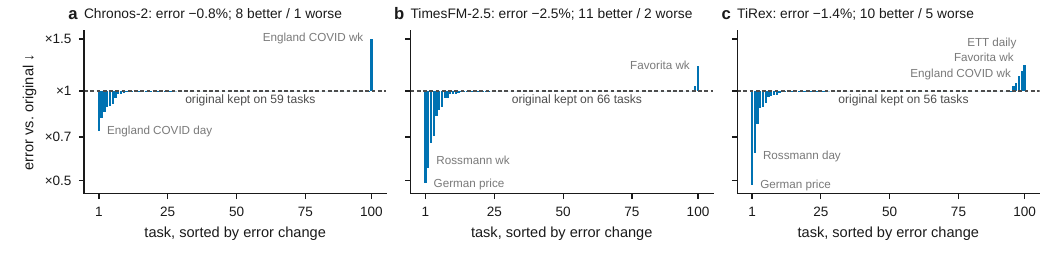}
  \caption{\textbf{Large gains where meaning matters, few losses.} \semlm, one bar per fev-bench task (100 per model),
  official windows: error relative to the same model's original forecast, sorted; bars at $\times1$ are tasks where the gate
  kept the original. Panel titles: error change over 100 tasks; tasks better / worse by more than 2\%. Labelled: tasks
  named in the text (``wk'' weekly, ``day'' daily).}
  \label{fig:app-pertask}
\end{figure*}

\paragraph{Every model, every operator, every source.} Table~\ref{tab:accuracy}: \method lowers the average error of
Chronos-2, TimesFM-2.5 and TiRex by 0.8--0.9\%, 2.5--3.2\% and 1.0--2.3\% with any of the three sources of laws, each of its three operators adds to the gain,
and it improves 8--12 tasks per model by more than 2\% while worsening 1--6. The gain comes where meaning matters: German
prices ($-51\%$ and $-52\%$ for TimesFM-2.5 and TiRex), Rossmann (up to $-45\%$, and $-53\%$ with \semst), UK COVID-19
running totals (up to $-33\%$), Redset query counts ($-4\%$ to $-15\%$). The gate's choices carry over to the unseen
official windows: where it picks a translation, the translation beats the original on 36 of 41, 28 of 34 and 38 of 44
tasks (\semlm; Fig.~\ref{fig:app-pertask}, Appendix~\ref{app:full}).

\paragraph{A univariate model overtakes a covariate model.} On the fev-bench leaderboard, TimesFM-2.5 with \method (0.4801
--0.4836 with the three sources) moves above Chronos-2 (0.4728), the leading covariate-reading TSFM, and even above Chronos-2 with \method. The
driver operator hands the univariate model the covariates that Chronos-2 reads natively (Q3).

\paragraph{The translation is what pays.} \semlm and \semst state different laws (a law on 67--70 tasks and drivers on
15--25, against 75 and 30), yet their projections give exactly the same gain on Chronos-2 and TimesFM-2.5, and the full
methods differ by less than one point. The gain comes from the translation, so \method works even without a language
model. A second open language model agrees: gpt-oss-120b, given the same prompt, lowers the error by 0.85\%, 2.76\% and
1.02\%, between \semlm and \semst on Chronos-2 and TimesFM-2.5 and below both on TiRex (Table~\ref{tab:accuracy}; 11 of
its 300 calls gave no usable answer, and those tasks keep the original, Appendix~\ref{app:devres}). What the language model adds is quality of the laws: they are more often true (the truth breaks a non-negativity law
on 7 task--model pairs for \semlm and 4 for gpt-oss-120b, against 15 for \semst, and a ``never decreases'' law on none against 3), they are safer
before the gate (projections on Chronos-2: $-0.94\%$ with no task worse, against $-0.46\%$ with 2), they include bounds no
history statistic states (relative humidity $\le100$), and each comes with a readable reason. The history statistics, in
turn, use every known covariate as a driver, which pays on Rossmann (Appendix~\ref{app:control}).

\paragraph{Off fev-bench.} We ran the frozen \method once on 30 tasks from other benchmarks that share no source with
fev-bench (3 windows each; Appendix~\ref{app:devres}). These tasks have no covariates, so only projection and
re-representation can act, and the gate picked projection wherever it translated. With laws from Qwen3-32B, gpt-oss-120b
or history statistics, \method lowers the error of all three TSFMs (by 0.14--0.19\%), changes 6--21 tasks per model, and
makes none of them worse; the largest gain is 2.7\% (Mexico City bike counts). The gains are small because these univariate
tasks offer only bounds and whole numbers to translate; what carries over is that the check and the gate keep translation
safe on data they never saw.

\subsection{Q2: Consistency}\label{sec:q1}

\begin{figure}[t]
  \centering
  \includegraphics[width=\columnwidth]{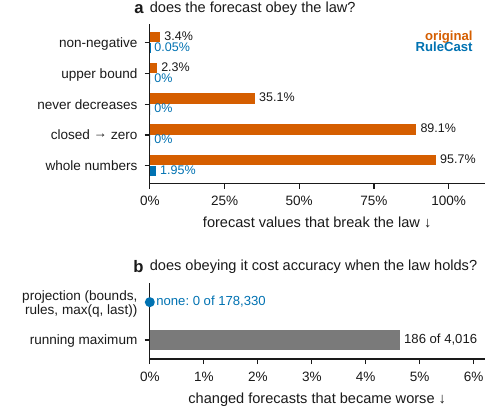}
  \caption{\textbf{The original forecasts break the laws; wherever \method translates, its forecasts break none, and
  projecting onto a law that holds costs nothing.}
  (a) Final \semlm: share of forecast quantile values of the official windows that break a law that passed the history check,
  pooled over three TSFMs and the tasks with that law (task--model pairs: non-negative 206, whole numbers 101, never
  decreases 9, closed$\to$zero 7, upper bound 7). The few violations left are on tasks where the gate kept the original
  forecast. (b) Development rounds: of the forecasts a translation changed where the law holds (one series, column and window), the share
  that became worse: projections (clipping to bounds and rule values, $\max(q,\text{last})$) against a running maximum along
  the horizon, which is not a projection.}
  \label{fig:projection}
\end{figure}

\paragraph{The original forecasts break the laws.} Figure~\ref{fig:projection}a counts, on the official windows, the
forecast values that break a law. The TSFMs' forecasts are not zero for 89\% of closed-store values, decrease on 35\% of
the steps of running totals, are negative for 3.4\% of quantities that cannot be negative, and are fractional for 96\% of
counts. Wherever \method translates, it breaks none of these laws.

\paragraph{Projecting onto a law that holds is free.} Proposition~\ref{prop:proj} guarantees that a projection cannot increase the
quantile loss when the law holds; Figure~\ref{fig:projection}b confirms it forecast by forecast. In our development rounds, clipping to
bounds, rule values and $\max(q,\text{last})$ changed 178{,}330 forecasts on fev-bench and none became worse; on a hold-out
set of 30 tasks from other sources, 2{,}110 changed and none became worse. A running maximum, the natural-looking alternative, worsens
186 of the 4{,}016 forecasts it changes, up to $\times1.8$: \method projects first.

\subsection{Q3: Interface}\label{sec:q2}

\begin{figure}[t]
  \centering
  \includegraphics[width=\columnwidth]{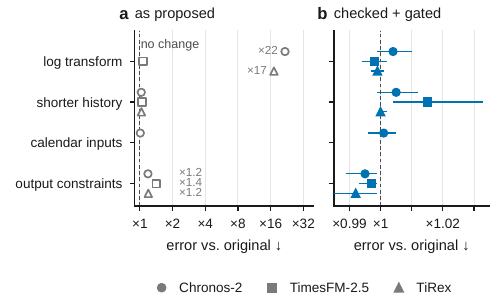}
  \caption{\textbf{The output is the safe channel; input channels the TSFM already handles do harm.} Development round. Error relative to the
  original model, geometric mean over the tasks where the channel was proposed by the language model. Marker shape: model. (a) Each channel
  applied as proposed (log scale; open grey markers). (b) After \method's protection (range guard for inputs; history check and
  \emph{definition} label for output laws) and the gate (filled blue markers), with 95\% bootstrap intervals over tasks (lines); note the much narrower scale.
  Calendar inputs apply only to Chronos-2, the one model that reads covariates.}
  \label{fig:channels}
\end{figure}

\paragraph{Put a law where the model has no slot for it.} Figure~\ref{fig:channels} applies each channel alone. Free-form
changes of the input are harmful as proposed (a log transform $\times22$ on Chronos-2, a shorter history 3--5\%) and never significantly
helps even when protected, because it repeats what a TSFM already does: scaling, choosing its history, learning the weekly
cycle. Laws on the output are the only channel that ends below zero on all three models once checked and gated.

\begin{figure}[t]
  \centering
  \includegraphics[width=\columnwidth]{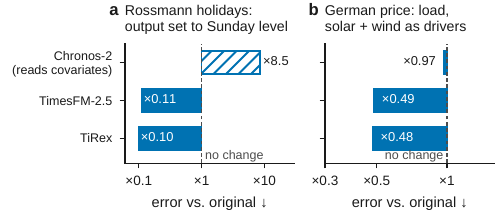}
  \caption{\textbf{\method is interface-aware: the same law helps a model that lacks the information and harms one that
  already reads it.} Error relative to the original model (log scale; hatched: worse). (a) Development round: Rossmann holidays, output set to
  a Sunday level, holiday steps of 6{,}690 store-windows. (b) Final \semlm, German prices, official windows, driver translation applied to all three models (load and
  solar-plus-wind forecasts). Chronos-2 reads \texttt{Open} and the drivers through its covariate input.}
  \label{fig:interface}
\end{figure}

\paragraph{Do not send what the model already reads.} Figure~\ref{fig:interface}a hands the same law through the same
rewrite to three models. Chronos-2 already reads the closure from \texttt{Open}; rewriting its holiday forecast a second
time multiplies its error by 8.5. TimesFM-2.5 and TiRex cannot read \texttt{Open}, and the same rewrite cuts their holiday
error by 89--90\%. This is why \method chooses the channel per interface.

\paragraph{Give the model what it cannot read.} The driver operator hands univariate models the covariates their
interface ignores. On German prices (Fig.~\ref{fig:interface}b) the original TimesFM-2.5 and TiRex have twice the error of
Chronos-2 (raw \sql 1.03 against 0.49); with the driver they reach 0.50, the level of the covariate-reading model, while
Chronos-2 itself barely changes ($\times0.97$). Across fev-bench the gate picks the driver on 10 tasks for TimesFM-2.5 and 7
for TiRex, among them Rossmann weekly ($-45\%$), Rohlik sales ($-12\%$ to $-14\%$) and French prices ($-12\%$).

\subsection{Q4: Reliability}\label{sec:q3}

\paragraph{Wrong laws become a gain.} Laws are often false for the data at hand: a language model bounds a load column
at zero that does go negative, or forces an online grocer's orders to zero on ``closed'' days. Applied as stated, its output
laws raise the error by 19\%, 42\% and 20\% (Fig.~\ref{fig:channels}a). \method's history check removes most of the damage,
and with the \emph{definition} label and the gate the same laws lower the error by 0.5\%, 0.3\% and 0.8\% with no task
worse, the only rows of Fig.~\ref{fig:channels}b significantly below $\times1$.

\begin{figure}[t]
  \centering
  \includegraphics[width=\columnwidth]{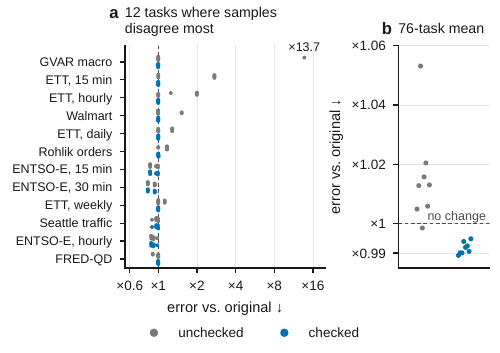}
  \caption{\textbf{\method absorbs the instability of a language model.} Development round: eight samples of the same language model
  (Qwen3-32B, temperature 0.6, an earlier prompt), Chronos-2. Grey: laws used as sampled; blue: laws that the history refutes are
  dropped. (a) The 12 tasks where the samples differ most; one dot per sample (log scale). (b) Geometric mean over the 76
  scored tasks; one dot per sample, grey left and blue right.}
  \label{fig:variance}
\end{figure}

\paragraph{Unstable laws become a stable gain.} A language model's answer is a sample. In a development round, eight
samples of the same language model change the forecast differently on 48 of the 68 tasks where any of them changes it, and accuracy follows (Fig.~\ref{fig:variance}): one task ranges from
$\times1.0$ to $\times13.7$, and the eight means over the 76 scored tasks from 0.998 to 1.053. With \method's history check the worst task falls
to $\times1.5$, and every sample lands below one (0.989--0.995). The definition label is unstable too, but the result of
\method is not (Appendix~\ref{app:devres}).

\section{Lessons: Three Failures That Shaped \method}\label{sec:atwork}

Each component of \method exists because a simpler design failed on a real, dated event. Figure~\ref{fig:failures} shows
the three failures that shaped it most; the full list is in Appendix~\ref{app:failures}.

\begin{figure*}[t]
  \centering
  \includegraphics[width=\textwidth]{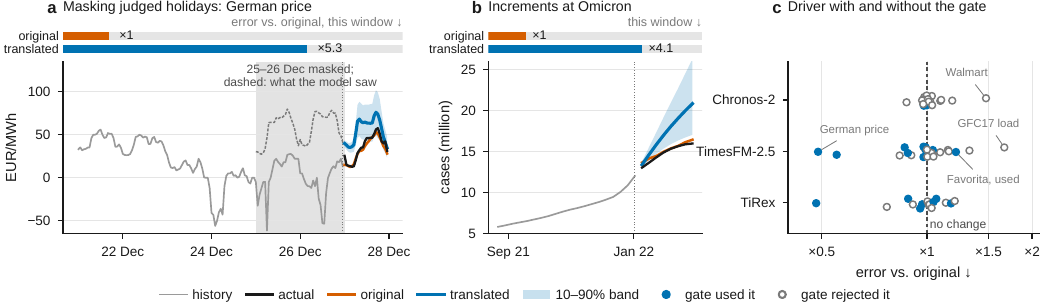}
  \caption{\textbf{Three failures and the rule each produced: masking a judged holiday ($\times5.3$), increments at a
  turning point ($\times4.1$), and drivers without the gate (24 task--model pairs worse, 19 of them blocked).} Official
  windows; (a, b) Chronos-2. (a) German prices, 27 December 2017: masking the judged holidays (25--26 December)
  replaces the low prices of the whole Christmas week by those of a week earlier (dashed: what the model saw); error $\times5.3$
  for this window. (b) England's cumulative cases from 2 January 2022, the Omicron wave: forecasting weekly increments extends
  the surge, and the sum overshoots; error $\times4.1$ for this window. (c) The driver operator applied wherever the language
  model names a driver, one dot per task and model: filled if the gate used it, hollow if it kept another candidate. The bars
  give the error of the shown window (a, b) relative to the original.}
  \label{fig:failures}
\end{figure*}

\paragraph{A judgment narrower than the event (Fig.~\ref{fig:failures}a).} An early version masked judged holidays in the
history, so that the model would not extrapolate from an unusual day. On 27 December 2017 the error of Chronos-2 rose
$\times5.3$: the judgment named 25 and 26 December, but the low prices covered the whole week, and after masking the model saw
normal prices and forecast a normal day. A TSFM reads unusual days as evidence; deleting them deletes evidence. \method
therefore masks only steps that a known covariate marks exactly, such as Rossmann's \texttt{Open}$\,=0$, where masking lowers
the error by 9--38\%.

\paragraph{A new variable at a turning point (Fig.~\ref{fig:failures}b).} Forecasting the weekly increments of a running
total and summing them is the strongest translation on UK COVID-19 counts (up to $-33\%$). At the Omicron wave, however, the
increments themselves were at a turning point: the model extended the surge and the sum overshot ($\times4.1$), while the
running total itself bent correctly. No backtest window before the wave could see it. A re-representation is not a
projection, so \method never applies one without the gate, and it projects first wherever a projection exists.

\paragraph{A driver that fits the history but not the future (Fig.~\ref{fig:failures}c).} A linear driver is a strong
translation where the relation is close to linear (German prices, $\times0.49$) and a harmful one where it is not (solar power
from irradiance, the Nordic price from load). Applied wherever the language model names a driver, it worsens 24
task--model pairs by more than 2\%. The gate blocks 19 of them, including the worst (GFC17 load, $\times1.67$; Walmart,
$\times1.48$), while keeping 11 of the 19 pairs the driver improves. The five it lets through, such as Favorita weekly
($\times1.21$), had backtest gains below 2\%; requiring a 2\% backtest gain removes Favorita on both models and every loss
on TimesFM-2.5 (Appendix~\ref{app:full}; a rule chosen after the fact).

\subsection*{Limitations}
We tested three TSFMs and two open language models (Qwen3-32B and gpt-oss-120b). The second benchmark (30 held-out
tasks) has no covariates, so the driver and mask operators are tested on fev-bench alone; a held-out benchmark with known
covariates would test them off fev-bench. Rules and running totals act on two to three tasks per model, so those
results are case studies. Tasks whose meaning the history cannot reveal, where a language model should add most,
need a benchmark built for them.

\section{Conclusion}\label{sec:conclusion}

We studied how to check a language model's judgments of real-world rules and translate them into the language of a frozen time series foundation model, and proposed \method,
which checks each law on the history, translates it into the model's interface by one of three generic operators and gates
it on a backtest. \method has the following properties:
\begin{itemize}[leftmargin=*,nosep]
  \item It is \prop{Consistent}: wherever it translates, the forecast obeys the laws, and a projection never increases the
  quantile loss when the law holds (178{,}330 changed forecasts, none worse).
  \item It is \prop{Source-agnostic}: laws from two open language models and laws from history statistics all improve all
  three TSFMs, also on a held-out benchmark, with no task-specific rule and no training; a language model adds
  readable reasons and laws that are more often true.
  \item It is \prop{Interface-aware}: the same law goes through the channel each model can use; a driver brings two
  univariate TSFMs to the level of a covariate-reading model on German prices, and lifts TimesFM-2.5 above Chronos-2 on the
  fev-bench leaderboard.
  \item It is \prop{Reliable}: the history check and the gate turn laws that raise the error by 19--42\% as stated into a
  gain, and absorb the sampling variance of a language model.
\end{itemize}
We also reported where translation fails: when it repeats what the model already reads, deletes evidence, or changes the
variable at a turning point. Every step is open: another source of laws (a language model, an expert, a domain table),
another TSFM or a new operator can be plugged in, and the failure modes we list are the checks such an extension should pass.

\bibliographystyle{ACM-Reference-Format}
\bibliography{refs}

\appendix
\section{Prompt of the Language Model}\label{app:prompt}
The full prompt of step 1 (one greedy call, Qwen3-32B). The placeholder \texttt{\{model\_txt\}}
is one sentence saying whether the model
reads covariates; the three data blocks are filled per task. Its examples (a closed store, a cumulative total, a load
forecast that drives a price, solar radiation) were written while we developed on fev-bench and match some of its tasks;
\semst, which uses no prompt, is as accurate (Appendix~\ref{app:control}).
{\tiny
\begin{verbatim}
You are the analyst in a forecasting system. Forecasts come from a pretrained
  time-series model that is FROZEN: {model_txt}
The model learns scale, trend and regular seasonality from the history by itself. What
  it cannot know is what the numbers MEAN in the real world.

Your only job: state real-world CONSTRAINTS that the future values must satisfy, which
  the model may violate because it does not know them. Examples:
- a count, a price that is regulated to be positive, or a sales amount cannot be
  negative ("lower": 0);
- a cumulative total can never decrease ("non_decreasing");
- a known covariate implies a value (a store marked closed sells nothing: if Open = 0
  then Sales = 0);
- a physical bound (a percentage lies in [0, 100]);
- hours of the day where the value is fixed (solar output is 0 at night) -- only if this
  is certain.
- the quantity is a count of discrete things (people, orders, items, transactions), so
  it takes integer values ("integer");
- a KNOWN future covariate physically or causally drives the target, so the target moves
  with it in a way the model cannot see
  from the target history alone (outdoor temperature drives electricity load; solar
  radiation drives solar output; a published
  load or generation forecast drives the electricity price; a promotion drives sales)
  ("driver"). Name only covariates that are
  given as known future covariates in the metadata. Calendar or holiday indicators are
  NOT drivers here (the model already
  learns calendar effects).

For every constraint, say whether it holds BY DEFINITION of the quantity (it cannot be
  otherwise, e.g. a count of people) or only TYPICALLY (usually true, but exceptions are
  possible, e.g. electricity prices are usually positive but can go negative; a net load
  or a temperature can go below zero). Be strict: anything that could in principle be
  violated is "typical". If you are not sure what a column measures, do not state a
  constraint for it. An empty list is a good answer when nothing is certain.

You see the task metadata, a summary of the history, per-column facts from the history,
  and an error profile of this model on the recent past (where it went wrong). The
  history facts must be respected: a constraint that the history already violates is
  wrong.

Answer briefly in prose, then ONE JSON object as the LAST thing (no markdown fences):
{
 "process": "<one sentence: what is measured>",
 "constraints": [
  {"columns": ["<target column>", ...] or ["*"], "kind": "lower" | "upper" |
  "non_decreasing" | "if_covariate" | "if_hour" | "integer" | "driver",
   "value": <number for lower/upper, or the forced value for if_covariate/if_hour>,
   "covariate": "<name, for if_covariate or driver>", "equals": <covariate value, for
  if_covariate>, "hours": [<0-23>, ..., for if_hour],
   "basis": "definition" | "typical", "reason": "<short>"}
 ]
}

Task metadata:
{meta}

Data summary (history before the first forecast; 10%/50%/90% quantiles over series):
{summary}

Per-column facts from the history (min, max, share of negative values, share of zeros,
  share of steps that decrease, all integers):
{colstats}

Error profile of this model on the recent past:
{profile}

\end{verbatim}
}

\FloatBarrier
\section{Implementation and Reproduction Checks}\label{app:impl}

\paragraph{Frozen models.} Every TSFM runs through its official fev-bench wrapper (fev 0.8.0; Chronos-2 at the commit of the
official results, TimesFM-2.5 and TiRex at the first commit that ships their wrapper). Per task, the ratio of our \sql to the
official one has median 1.0000 for all three models and lies in $[1.0000, 1.0001]$ (Chronos-2), $[0.9996, 1.0002]$
(TimesFM-2.5) and $[0.9968, 1.0013]$ (TiRex); every task is within 1\%, and the dataset fingerprints match on all 100 tasks.
Moirai-2.0 (covariates off) matches its official result on all 32 calendar tasks.

\paragraph{The rewrite path.} A translation that changes nothing reproduces the original forecast exactly (maximum difference
0 on 5 tasks $\times$ 3 models), so every difference in the paper comes from a translation, not from the code path that
applies it.

\paragraph{Language model.} Qwen3-32B in bfloat16, served by vLLM on one NVIDIA RTX PRO 6000 GPU, greedy decoding, context
32{,}768 tokens. The JSON is parsed from the end of the answer; an answer that cannot be parsed is treated as an empty list
(2 of 300 answers, both for Chronos-2). Judging all 100 tasks took 10--16 minutes per TSFM (file timestamps).

\paragraph{Cost of the TSFM runs.} At most four extra TSFM runs per task (one per candidate) on the backtest windows, and the
same on the official windows; the driver adds one ridge fit per series and window. \method needs no training and no
task-specific code.

\section{What the Language Model States}\label{app:judge}

\paragraph{Counts.} Table~\ref{tab:app-judge} counts the judgments of the final prompt. The language model states nothing on
20 of 100 tasks per model, which the prompt allows (``an empty list is a good answer when nothing is certain''). Most
judgments are lower bounds and integer laws; drivers are almost always labelled \emph{typical}, as the prompt intends for
causal statements, which is why the history check keeps drivers with either label (\S\ref{sec:method}). The judgments differ
between the three models because the prompt includes each model's own recent errors.

\begin{table}[t]
  \caption{Judgments of Qwen3-32B with the final prompt (one greedy call per task and model): statements (tasks), by type
  and label, before the history check (a driver that names no known covariate is dropped before
  translation, which is why \S\ref{sec:q4} counts fewer driver tasks). Def.: \emph{definition}; typ.: \emph{typical}. Empty answer: the JSON list is empty;
  the same 20 tasks for all three models (15 observability-metric tasks, ETT 15 min and hourly, three KDD Cup wind
  tasks).}
  \label{tab:app-judge}
  \small
  \begin{adjustbox}{max width=\columnwidth}
  \begin{tabular}{@{}llccc@{}}
    \toprule
    type & label & Chronos-2 & TimesFM-2.5 & TiRex \\
    \midrule
    lower bound & def. & 86 (68) & 92 (67) & 66 (64) \\
                & typ. & 12 (11) & 36 (14) & 21 (15) \\
    integer & def. & 34 (34) & 32 (32) & 37 (37) \\
            & typ. & 0 & 2 (2) & 0 \\
    upper bound & def. / typ. & 4 (3) / 1 (1) & 3 (3) / 0 & 1 (1) / 0 \\
    never decreases & def. / typ. & 4 (4) / 1 (1) & 3 (3) / 0 & 3 (3) / 0 \\
    covariate rule & def. / typ. & 6 (5) / 2 (1) & 4 (4) / 2 (2) & 6 (5) / 1 (1) \\
    hour rule & typ. & 1 (1) & 1 (1) & 1 (1) \\
    driver & typ. / def. & 42 (23) / 0 & 54 (25) / 0 & 27 (16) / 2 (1) \\
    \midrule
    empty answer & & 20 & 20 & 20 \\
    \bottomrule
  \end{tabular}
  \end{adjustbox}
\end{table}

\paragraph{Examples.} Table~\ref{tab:app-examples} quotes judgments verbatim. The decisive ones are short and correct
(Rossmann, UK COVID-19, German prices). The same answers also contain false statements that read just as confidently: an
online grocer's orders forced to zero on ``closed'' days, unemployment counts in thousands bounded by 100, weekly transformer
loads that ``should not decrease''. Each of these is refuted by the task's own history.

\begin{table*}[t]
  \caption{Judgments quoted verbatim from the language model's JSON (reason field), with what \method does with them.}
  \label{tab:app-examples}
  \small
  \begin{adjustbox}{max width=\textwidth}
  \begin{tabular}{@{}lllp{7.2cm}l@{}}
    \toprule
    task (model) & judgment & label & reason (verbatim) & outcome \\
    \midrule
    Rossmann, daily (TiRex) & Open $=0\Rightarrow$ Sales $=0$ & def. & ``Stores that are closed (Open=0) cannot generate sales'' & kept; mask picked, $-38\%$ \\
    UK COVID-19, weekly (TimesFM-2.5) & cumulative columns never decrease & def. & ``Cumulative totals must never decrease'' & kept; increments picked, $-33\%$ \\
    German prices (TimesFM-2.5) & driver: PV+Wind Forecast & typ. & ``Electricity prices typically fall with higher renewable (PV+wind) generation due to supply increases.'' & kept; driver picked, $-51\%$ \\
    Rossmann, weekly (TimesFM-2.5) & driver: Promo & typ. & ``Promotions typically increase sales'' & kept; driver picked, $-45\%$ \\
    Redset, 15 min (TiRex) & integer & def. & ``All historical values are integers (discrete events/resources)'' & kept; projection picked, $-12\%$ \\
    Jena weather (Chronos-2) & humidity $\le100$ & def. & ``relative humidity cannot exceed 100\%'' & kept \\
    \midrule
    Rohlik orders, daily (Chronos-2) & shops\_closed $=1\Rightarrow$ orders $=0$ & def. & ``No orders can occur when stores are closed'' & refuted by history \\
    FRED-QD macro (Chronos-2) & UEMP5TO14 etc.\ $\le100$ & def. & ``Percentage values cannot exceed 100'' & refuted by history \\
    ETT, weekly (Chronos-2) & HUFL, LUFL, MUFL never decrease & def. & ``Transformer load measurements should not decrease within a week'' & refuted by history \\
    ETT, daily (TiRex) & HUFL, LUFL, \dots\ $\ge0$ & def. & ``Physical quantities (temperatures/loads) cannot be negative'' & passes history; false later, $+22\%$ \\
    \bottomrule
  \end{tabular}
  \end{adjustbox}
\end{table*}

\paragraph{What the history check removes.} The check drops 12 judgments on 6 tasks for Chronos-2, 6 on 3 tasks for
TimesFM-2.5 and 5 on 4 tasks for TiRex. They fall into four groups:
\begin{itemize}[leftmargin=*,nosep]
  \item ``closed $\Rightarrow$ zero'' on Rohlik (all three models; the shops are an online grocer that takes 2--9 thousand
  orders on days marked closed);
  \item upper bounds of 100 on FRED unemployment counts (Chronos-2, TimesFM-2.5);
  \item ``never decreases'' on weekly ETT loads (Chronos-2);
  \item an integer law on FRED payrolls (Chronos-2, TiRex).
\end{itemize}
No \emph{definition} lower bound is removed in the final round: the prompt shows each column's share of negative values,
and the language model no longer states the false non-negativity laws of our earlier rounds (Appendix~\ref{app:devres}). A
law can still pass the check and fail later: ETT daily load columns first go negative after the cut-off
(Table~\ref{tab:app-examples}, last row).

\paragraph{Violations per model.} Table~\ref{tab:app-viol} splits Fig.~\ref{fig:projection}a by model. TimesFM-2.5's
official configuration already clips at zero, so it breaks a lower bound on only 3 tasks.

\begin{table}[t]
  \caption{Final \method, official windows. Share of forecast quantile values that break a judged law that passed the
  history check, for the original forecast and for \method, and share of true values that break it (truth); in parentheses:
  tasks where the original breaks it.}
  \label{tab:app-viol}
  \small
  \begin{adjustbox}{max width=\columnwidth}
  \begin{tabular}{@{}lccc@{}}
    \toprule
    law & Chronos-2 & TimesFM-2.5 & TiRex \\
    \midrule
    lower bound & 3.35\% (41) / 0.02\% / 0.004\% & 0.02\% (3) / 0.02\% / 0.019\% & 6.62\% (44) / 0.11\% / 0.010\% \\
    upper bound & 3.99\% (2) / 0 / 0 & 1.20\% (1) / 0 / 0 & 0 / 0 / 0 \\
    never decreases & 30.2\% (3) / 0 / 0 & 42.8\% (3) / 0 / 0 & 32.2\% (3) / 0 / 0 \\
    closed $\to$ zero & 99.99\% (3) / 0 / 0 & 66.9\% (2) / 0 / 0 & 100\% (2) / 0 / 0 \\
    integer & 99.9\% (33) / 1.56\% / 0 & 85.5\% (32) / 1.80\% / 0 & 99.9\% (36) / 2.48\% / 0 \\
    \bottomrule
  \end{tabular}
  \end{adjustbox}
\end{table}

\FloatBarrier
\section{Full Results on fev-bench}\label{app:full}

All results in this section are for \semlm; \semst is compared with it in Appendix~\ref{app:control}.

\paragraph{Where the gain comes from.} Figure~\ref{fig:app-pertask} sorts the 100 tasks by their error change. The gate
keeps the original forecast on 59, 66 and 56 tasks (Chronos-2, TimesFM-2.5, TiRex). Of the tasks it changes, most move by
less than 2\%: these are projections onto bounds and integers that the TSFM nearly respects already. The geometric mean is
carried by a handful of tasks where meaning matters (German prices, Rossmann, UK COVID-19 running totals), and the few
losses are the cases analysed in \S\ref{sec:atwork}. Table~\ref{tab:app-pertask} lists every task.

\paragraph{Each operator alone.} Table~\ref{tab:app-arms} applies each operator wherever the judgments call for it, without
the gate. Projection alone is already safe on average (at most 2 tasks worse, by bounds that are false in the future; \S\ref{sec:atwork}). The two re-representations act on few tasks
but with large effects. The driver is the operator that most needs the gate: applied everywhere, it raises Chronos-2's error
by 2.6\% (the model already reads the covariates) and worsens 6--11 tasks on every model, mostly through linear fits of nonlinear
relations (solar power from irradiance, prices from load; Table~\ref{tab:lessons}).

\begin{table}[t]
  \caption{Each operator applied wherever the judgments call for it, with no gate. ``$n$; $c$; $b$/$w$'': number of tasks,
  error change over them (geometric mean of the error ratio against the original forecast), tasks better / worse by more
  than 2\%. Official windows.}
  \label{tab:app-arms}
  \small
  \begin{adjustbox}{max width=\columnwidth}
  \begin{tabular}{@{}lccc@{}}
    \toprule
    operator & Chronos-2 & TimesFM-2.5 & TiRex \\
    \midrule
    project (definition + integer) & 69; $-0.9\%$; 7/0 & 70; $-0.5\%$; 6/2 & 67; $-0.7\%$; 7/1 \\
    increments, summed level by level & 3; $-3.9\%$; 2/1 & 3; $-22.9\%$; 3/0 & 3; $-15.1\%$; 2/1 \\
    increments, independent & 3; $+5.9\%$; 2/1 & 3; $-14.3\%$; 3/0 & 3; $-7.9\%$; 2/1 \\
    mask ruled steps & 3; $-10.9\%$; 3/0 & 2; $-19.0\%$; 2/0 & 2; $-25.1\%$; 2/0 \\
    drive & 23; $+2.6\%$; 5/7 & 25; $-1.6\%$; 8/11 & 15; $-4.3\%$; 6/6 \\
    \bottomrule
  \end{tabular}
  \end{adjustbox}
\end{table}

\begin{figure*}[t]
  \centering
  \includegraphics[width=\textwidth]{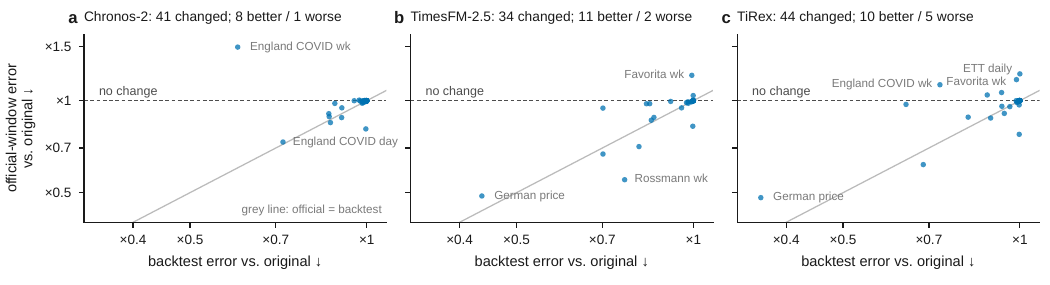}
  \caption{\textbf{The backtest predicts the official result except at turning points.} One dot per task where the gate
  picks a translation: its error relative to the original forecast on the backtest windows, which end before the first
  official forecast date (x), and on the official windows (y), both log scale. Dots above the dashed line are the tasks
  where the gate was wrong; the grey diagonal marks equal backtest and official change.}
  \label{fig:app-gate}
\end{figure*}

\paragraph{The gate.} Figure~\ref{fig:app-gate} compares, for every task where the gate picks a translation, the backtest
error that made the choice with the official error. On the official windows the chosen translation is better than the
original on 36 of 41 tasks (Chronos-2), 28 of 34 (TimesFM-2.5) and 38 of 44 (TiRex), and worse by more than 2\% on 1, 2 and
5. For TimesFM-2.5 and TiRex the two errors agree (correlation of their logarithms 0.83 and 0.75); for Chronos-2 the
correlation is $-0.16$, because its largest backtest gain (England weekly cumulative cases, backtest $\times0.60$) turns into
its only loss at the Omicron wave ($\times1.50$; Fig.~\ref{fig:failures}b). Most picks rest on small backtest gains: 30, 21
and 33 of the chosen translations improve the backtest by less than 2\%, and the losses on Favorita (TimesFM-2.5, TiRex) are
among them. Requiring a backtest gain of at least 2\% (chosen after seeing the official windows, so not part of \method)
gives $-0.49\%$, $-2.49\%$ and $-1.44\%$ with 1, 0 and 3 tasks worse. Table~\ref{tab:app-gate} puts the gate between two references: over all
candidate pairs, the backtest and the official windows agree on whether a translation helps 78\%, 86\% and 78\% of the time;
an oracle that picks the best candidate on the official windows themselves would reach $-1.31\%$, $-3.12\%$ and $-2.68\%$,
so the gate keeps 59\%, 80\% and 52\% of the attainable gain (in log error).

\begin{table}[t]
  \caption{The gate against references (official windows; error change, tasks better / worse by more than 2\%). Margin:
  a translation is used only if it improves the backtest by at least that much (post hoc). Oracle: best candidate chosen
  on the official windows (not attainable).}
  \label{tab:app-gate}
  \small
  \begin{adjustbox}{max width=\columnwidth}
  \begin{tabular}{@{}lccc@{}}
    \toprule
    & Chronos-2 & TimesFM-2.5 & TiRex \\
    \midrule
    gate (\semlm, margin 0) & $-0.77\%$; 8/1 & $-2.49\%$; 11/2 & $-1.41\%$; 10/5 \\
    margin 1\% & $-0.54\%$; 7/1 & $-2.51\%$; 10/0 & $-1.30\%$; 8/4 \\
    margin 2\% & $-0.49\%$; 7/1 & $-2.49\%$; 10/0 & $-1.44\%$; 8/3 \\
    margin 5\% & $-0.49\%$; 7/1 & $-2.41\%$; 9/0 & $-1.40\%$; 7/3 \\
    \midrule
    oracle & $-1.31\%$ & $-3.12\%$ & $-2.68\%$ \\
    sign agreement (candidate--task pairs) & 79/101 & 89/103 & 70/90 \\
    \bottomrule
  \end{tabular}
  \end{adjustbox}
\end{table}

\paragraph{Leaderboard.} Table~\ref{tab:app-leader} gives the fev-bench skill score (47 official models plus ours,
Seasonal Naive baseline) as operators are added. The plain models score 0.4728, 0.4668 and 0.4268; \method adds 0.4, 1.3 and
0.8 skill points. TimeRSI~\cite{liu2026timersi}, the leader, scores 0.518 with a closed-API coding agent.

\begin{table}[t]
  \caption{fev-bench skill score (higher is better) as operators are added; the gate chooses among them per task.}
  \label{tab:app-leader}
  \small
  \begin{tabular}{@{}lccc@{}}
    \toprule
    & Chronos-2 & TimesFM-2.5 & TiRex \\
    \midrule
    original & 0.4728 & 0.4668 & 0.4268 \\
    project & 0.4762 & 0.4701 & 0.4296 \\
    + re-represent & 0.4768 & 0.4730 & 0.4311 \\
    + drive (\semlm) & \textbf{0.4769} & \textbf{0.4801} & \textbf{0.4349} \\
    \bottomrule
  \end{tabular}
\end{table}

\begin{table*}[p]
  \caption{Every fev-bench task: the translation the gate picks for each model and the official error relative to that
  model's original forecast. -- : original kept (ratio 1); P: projection only; I: running total forecast as increments; M:
  ruled steps masked; D: driver. Every translation is followed by the projection. Bold: better by more than 2\%; italic:
  worse by more than 2\%.}
  \label{tab:app-pertask}
  \scriptsize
  \begin{tabular}[t]{@{}l@{\hspace{3pt}}c@{\hspace{2pt}}r@{\hspace{5pt}}c@{\hspace{2pt}}r@{\hspace{5pt}}c@{\hspace{2pt}}r@{}}
\toprule
task & \multicolumn{2}{c}{Chronos-2} & \multicolumn{2}{c}{TimesFM-2.5} & \multicolumn{2}{c}{TiRex} \\ \midrule
australian\_tourism & -- &  & -- &  & -- &  \\
bizitobs\_l2c\_1H & -- &  & -- &  & P & 1.00 \\
bizitobs\_l2c\_5T & P & 1.00 & P & 1.00 & -- &  \\
boomlet\_1062 & -- &  & -- &  & -- &  \\
boomlet\_1209 & -- &  & -- &  & -- &  \\
boomlet\_1225 & -- &  & -- &  & -- &  \\
boomlet\_1230 & -- &  & -- &  & -- &  \\
boomlet\_1282 & -- &  & -- &  & -- &  \\
boomlet\_1487 & -- &  & -- &  & -- &  \\
boomlet\_1631 & -- &  & -- &  & -- &  \\
boomlet\_1676 & -- &  & -- &  & -- &  \\
boomlet\_1855 & -- &  & -- &  & -- &  \\
boomlet\_1975 & -- &  & -- &  & -- &  \\
boomlet\_2187 & -- &  & -- &  & -- &  \\
boomlet\_285 & -- &  & -- &  & -- &  \\
boomlet\_619 & -- &  & -- &  & -- &  \\
boomlet\_772 & -- &  & -- &  & -- &  \\
boomlet\_963 & -- &  & -- &  & -- &  \\
ecdc\_ili & P & 1.00 & -- &  & P & 1.00 \\
entsoe\_15T & -- &  & -- &  & -- &  \\
entsoe\_1H & D & 1.00 & -- &  & -- &  \\
entsoe\_30T & -- &  & -- &  & -- &  \\
epf\_be & D & \textbf{0.98} & D & \textbf{0.98} & D & \textbf{0.96} \\
epf\_de & -- &  & D & \textbf{0.49} & D & \textbf{0.48} \\
epf\_fr & -- &  & D & \textbf{0.88} & -- &  \\
epf\_np & -- &  & -- &  & -- &  \\
epf\_pjm & -- &  & D & 0.99 & -- &  \\
ercot\_1D & -- &  & -- &  & -- &  \\
ercot\_1H & -- &  & -- &  & -- &  \\
ercot\_1M & -- &  & -- &  & -- &  \\
ercot\_1W & -- &  & -- &  & -- &  \\
ETT\_15T & -- &  & -- &  & -- &  \\
ETT\_1D & -- &  & -- &  & P & \textit{1.22} \\
ETT\_1H & -- &  & -- &  & -- &  \\
ETT\_1W & -- &  & -- &  & -- &  \\
favorita\_stores\_1D & P & 1.00 & -- &  & P & 1.00 \\
favorita\_stores\_1M & -- &  & -- &  & -- &  \\
favorita\_stores\_1W & P & 1.00 & D & \textit{1.21} & D & \textit{1.17} \\
favorita\_transactions\_1D & P & 1.00 & P & 1.00 & P & 1.00 \\
favorita\_transactions\_1M & -- &  & -- &  & -- &  \\
favorita\_transactions\_1W & P & 1.00 & P & 1.00 & P & 1.00 \\
fred\_md\_2025/cee & P & 1.00 & -- &  & -- &  \\
fred\_md\_2025/macro & P & 1.00 & -- &  & -- &  \\
fred\_qd\_2025/cee & -- &  & -- &  & -- &  \\
fred\_qd\_2025/macro & -- &  & -- &  & -- &  \\
gvar & -- &  & -- &  & -- &  \\
hermes & -- &  & -- &  & -- &  \\
hierarchical\_sales\_1D & P & 0.99 & P & 0.99 & P & 0.99 \\
hierarchical\_sales\_1W & P & 1.00 & P & 1.00 & P & 1.00 \\
hospital & -- &  & -- &  & -- &  \\
\bottomrule
\end{tabular}\hfill
\begin{tabular}[t]{@{}l@{\hspace{3pt}}c@{\hspace{2pt}}r@{\hspace{5pt}}c@{\hspace{2pt}}r@{\hspace{5pt}}c@{\hspace{2pt}}r@{}}
\toprule
task & \multicolumn{2}{c}{Chronos-2} & \multicolumn{2}{c}{TimesFM-2.5} & \multicolumn{2}{c}{TiRex} \\ \midrule
hospital\_admissions\_1D & P & 1.00 & -- &  & P & 1.00 \\
hospital\_admissions\_1W & -- &  & -- &  & P & 1.00 \\
jena\_weather\_10T & P & 1.00 & -- &  & P & 1.00 \\
jena\_weather\_1D & -- &  & -- &  & -- &  \\
jena\_weather\_1H & P & 1.00 & P & 1.00 & P & 1.00 \\
kdd\_cup\_2022\_10T & -- &  & -- &  & -- &  \\
kdd\_cup\_2022\_1D & -- &  & -- &  & -- &  \\
kdd\_cup\_2022\_30T & -- &  & -- &  & -- &  \\
LOOP\_SEATTLE\_1D & -- &  & -- &  & -- &  \\
LOOP\_SEATTLE\_1H & -- &  & -- &  & P & 1.00 \\
LOOP\_SEATTLE\_5T & P & 1.00 & -- &  & P & 1.00 \\
m5\_1D & P & 0.98 & P & 0.98 & P & 0.99 \\
m5\_1M & P & 0.99 & P & 1.00 & P & 1.00 \\
m5\_1W & D & 1.00 & P & 0.99 & P & 1.00 \\
M\_DENSE\_1D & -- &  & -- &  & -- &  \\
M\_DENSE\_1H & P & 1.00 & -- &  & P & 1.00 \\
proenfo\_gfc12 & P & 1.00 & P & 1.00 & D & \textit{1.04} \\
proenfo\_gfc14 & D & 1.00 & D & \textit{1.04} & -- &  \\
proenfo\_gfc17 & -- &  & -- &  & D & \textit{1.06} \\
redset\_15T & P & \textbf{0.85} & P & \textbf{0.95} & P & \textbf{0.88} \\
redset\_1H & P & \textbf{0.95} & P & 0.99 & P & \textbf{0.96} \\
redset\_5T & P & 0.99 & P & 1.00 & P & 1.00 \\
restaurant & P & 1.00 & P & 1.00 & P & 1.00 \\
rohlik\_orders\_1D & -- &  & P & 1.00 & P & 1.00 \\
rohlik\_orders\_1W & P & 1.00 & -- &  & -- &  \\
rohlik\_sales\_1D & -- &  & -- &  & P & 1.00 \\
rohlik\_sales\_1W & M & \textbf{0.91} & D & \textbf{0.86} & D & \textbf{0.88} \\
rossmann\_1D & M & \textbf{0.89} & M & \textbf{0.71} & M & \textbf{0.62} \\
rossmann\_1W & M & \textbf{0.88} & D & \textbf{0.55} & M & \textbf{0.91} \\
solar\_1D & -- &  & -- &  & -- &  \\
solar\_1W & -- &  & -- &  & -- &  \\
solar\_with\_weather\_15T & D & 0.99 & P & 1.00 & P & 1.00 \\
solar\_with\_weather\_1H & D & 1.00 & -- &  & D & \textbf{0.97} \\
SZ\_TAXI\_15T & P & 1.00 & -- &  & P & 1.00 \\
SZ\_TAXI\_1H & P & 1.00 & -- &  & P & 1.00 \\
uci\_air\_quality\_1D & -- &  & D & \textbf{0.98} & -- &  \\
uci\_air\_quality\_1H & -- &  & D & 0.99 & P & 1.00 \\
uk\_covid\_nation\_1D/cumulative & I & \textbf{0.73} & P & \textbf{0.95} & P & \textbf{0.97} \\
uk\_covid\_nation\_1D/new & P & 1.00 & P & 1.00 & P & 1.00 \\
uk\_covid\_nation\_1W/cumulative & I & \textit{1.50} & I & \textbf{0.67} & I & \textit{1.13} \\
uk\_covid\_nation\_1W/new & P & 1.00 & -- &  & P & 1.00 \\
uk\_covid\_utla\_1D/new & P & 1.00 & P & 1.00 & P & 1.00 \\
uk\_covid\_utla\_1W/cumulative & I & \textbf{0.81} & I & \textbf{0.82} & I & \textbf{0.78} \\
us\_consumption\_1M & -- &  & -- &  & -- &  \\
us\_consumption\_1Q & -- &  & P & 1.00 & -- &  \\
us\_consumption\_1Y & -- &  & -- &  & -- &  \\
walmart & P & 1.00 & -- &  & -- &  \\
world\_co2\_emissions & -- &  & P & 1.00 & P & 1.00 \\
world\_life\_expectancy & -- &  & -- &  & -- &  \\
world\_tourism & -- &  & -- &  & -- &  \\
\bottomrule
\end{tabular}

\end{table*}

\FloatBarrier
\section{\semst: Laws from History Statistics}\label{app:control}

\paragraph{Design.} \semst replaces the language model in step 1 by rules on the history before the first forecast date, and keeps
steps 2--4 unchanged (same check, operators, candidates and gate). The rules and the way the result would be read were fixed
before any number of \semst was computed. Per target column:
\begin{itemize}[leftmargin=*,nosep]
  \item lower bound 0 if no past value is negative;
  \item rounding (with lower bound 0) if every past value is an integer;
  \item ``never decreases'' (projection, plus the two increment candidates) if no past step decreases (re-checked at 0.5\%);
  \item ``covariate $=v\Rightarrow$ zero'' for every known covariate with at most ten distinct values and every value $v$, if
  the rule fires on at least ten past steps and passes the 0.5\% check; with the mask candidate;
  \item every numeric known covariate as a driver.
\end{itemize}
The same rules for every model. They give a law on 75 tasks (lower bound 74, integer 37, never decreases 5, covariate rule
2) and drivers on 30, against 67--70 tasks with a law and 15--25 with a driver for the language model
(Table~\ref{tab:accuracy}). Running \semst needed new TSFM runs for the drivers on the official windows (30 tasks) and
for the increment arms on the tasks only \semst triggers.

\begin{table}[t]
  \caption{\semlm against \semst, official windows, 100 tasks. Error change; tasks better / worse by
  more than 2\%; tasks where the gate picks a translation; fev-bench skill score (each variant added alone to the 47
  official models).}
  \label{tab:app-control}
  \small
  \begin{adjustbox}{max width=\columnwidth}
  \begin{tabular}{@{}llccc@{}}
    \toprule
    & & Chronos-2 & TimesFM-2.5 & TiRex \\
    \midrule
    \semlm & error change; $b$/$w$ & $-0.77\%$; 8/1 & $-2.49\%$; 11/2 & $-1.41\%$; 10/5 \\
            & changed; skill & 41; 0.4769 & 34; 0.4801 & 44; 0.4349 \\
    \semst & error change; $b$/$w$ & $-0.89\%$; 9/1 & $-3.15\%$; 12/2 & $-2.33\%$; 11/6 \\
            & changed; skill & 47; 0.4775 & 36; 0.4836 & 49; 0.4402 \\
    \midrule
    \multicolumn{2}{@{}l}{\semlm vs.\ \semst, tasks better / worse by 2\%} & 1 / 2 & 1 / 4 & 2 / 4 \\
    \bottomrule
  \end{tabular}
  \end{adjustbox}
\end{table}

\paragraph{Result.} Table~\ref{tab:app-control}: the two sources are equally good, \semst slightly better on every model; the
two differ by more than 2\% on only 3--6 tasks. Where \semst is better, it is through the driver with all known
covariates: Rossmann (weekly on all three models, daily on TimesFM-2.5 and TiRex), Rohlik daily sales (TimesFM-2.5, TiRex), UCI air quality (all three). Where \semlm is better, it is
through a translation \semst does not have or does not pick: on Rohlik weekly sales, masking the days without
orders (Chronos-2) and the named drivers (TimesFM-2.5); the solar driver \texttt{day\_length} (TiRex); and keeping the original on ETT weekly, where the
\semst's lower bound (no negative value in the history) is false later (TiRex $\times1.12$).

\paragraph{How often the laws are false.} On the official windows, the true values break a non-negativity law of \semlm
on 7 task--model pairs (0.011\% of true values) and one of \semst on 15 (0.017\%); they break a ``never decreases'' law of
\semst on 3 pairs and none of \semlm. Every other law of either source holds on the truth.

\paragraph{Each operator without the gate.} Table~\ref{tab:app-control-arms} compares the candidates before the gate. The
language model's projections are safer on Chronos-2, and it never triggers the increment arms on series that only happen
not to decrease (a FRED macro task and an observability-metrics task, where independent increments raise the error up to
$\times2.6$). Applied where proposed, its drivers gain less than all known covariates on every model. After the gate these differences cancel.

\begin{table}[t]
  \caption{Each candidate applied wherever it is proposed, no gate, \semlm / \semst: tasks; error change over them;
  tasks better / worse by more than 2\%.}
  \label{tab:app-control-arms}
  \small
  \begin{adjustbox}{max width=\columnwidth}
  \begin{tabular}{@{}llccc@{}}
    \toprule
    & & Chronos-2 & TimesFM-2.5 & TiRex \\
    \midrule
    project & \semlm & 69; $-0.94\%$; 7/0 & 70; $-0.45\%$; 6/2 & 67; $-0.74\%$; 7/1 \\
            & \semst & 75; $-0.46\%$; 6/2 & 75; $-0.41\%$; 6/2 & 75; $-0.49\%$; 7/2 \\
    increments, by level & \semlm & 3; $-3.9\%$; 2/1 & 3; $-22.9\%$; 3/0 & 3; $-15.1\%$; 2/1 \\
            & \semst & 5; $-0.7\%$; 2/2 & 5; $-12.8\%$; 3/1 & 5; $-8.3\%$; 2/2 \\
    increments, independent & \semlm & 3; $+5.9\%$; 2/1 & 3; $-14.3\%$; 3/0 & 3; $-7.9\%$; 2/1 \\
            & \semst & 5; $+26.4\%$; 2/3 & 5; $+9.3\%$; 3/1 & 5; $+16.1\%$; 2/3 \\
    mask & \semlm & 3; $-10.9\%$; 3/0 & 2; $-19.0\%$; 2/0 & 2; $-25.1\%$; 2/0 \\
            & \semst & 2; $-11.6\%$; 2/0 & 2; $-19.0\%$; 2/0 & 2; $-25.1\%$; 2/0 \\
    drive & \semlm & 23; $+2.6\%$; 5/7 & 25; $-1.6\%$; 8/11 & 15; $-4.3\%$; 6/6 \\
            & \semst & 30; $-0.1\%$; 8/9 & 30; $-4.2\%$; 10/13 & 30; $-7.3\%$; 11/8 \\
    \bottomrule
  \end{tabular}
  \end{adjustbox}
\end{table}

\paragraph{Reading.} The two sources match, as we had fixed in advance to report if they did. For \method this means
that its gain comes from the translation (the check, the three operators and the gate) and that it works without a language
model. The language model contributes a safer set of raw candidates and a readable record of why each translation was made.
fev-bench describes many columns by generic names (\texttt{target}, \texttt{target\_0}, \dots), and the laws that pay on it
are ones the history already shows or that any known covariate supplies; tasks whose meaning the history cannot reveal are
where a language model should add most.

\FloatBarrier
\section{All Failures and the Design Rule Each Produced}\label{app:failures}

Table~\ref{tab:lessons} lists every failure we met while building \method, in one form.

\begin{table*}[t]
  \caption{Lessons: what we did, how much worse it got, why, what we changed, and the result after the change. Error
  changes are geometric means over the tasks concerned, or per window where stated. Rows marked * are post hoc and not yet
  validated on new data.}
  \label{tab:lessons}
  \small
  \begin{adjustbox}{max width=\textwidth}
  \begin{tabular}{@{}p{3.6cm}p{3.4cm}p{4.4cm}p{3.6cm}p{3.2cm}@{}}
    \toprule
    What we did & How much worse & Why & What we changed & After \\
    \midrule
    1.~Used the language model's constraints as proposed & $+19\%$, $+42\%$, $+20\%$ (three models) & Some are false for the data
    (a bound on a column that goes negative) & Check per column on history; keep \emph{definition} only; gate &
    $-0.5\%$, $-0.3\%$, $-0.8\%$; 0 tasks worse \\
    2.~Let it propose any input change & Log transform alone $+2072\%$ (Chronos-2) & TSFMs scale the input themselves &
    Prompt states what the model already does & no such proposals \\
    3.~Sent a judgment the model already reads & Rossmann holidays $\times8.5$ (Chronos-2) & Closure counted twice (\texttt{Open}
    and the rewrite) & Translate per interface & $\times0.11$, $\times0.10$ (univariate models) \\
    4.~Masked judged holidays in the history & $\times1.31$--$1.38$ when one is in the last week of context &
    The event covers a period, the judgment names days & Mask only states a covariate marks exactly & Rossmann $-9\%$ to $-38\%$ \\
    5.~Enforced monotonicity by a running maximum & 186 of 4{,}016 forecasts worse, up to $\times1.8$ & Not a projection &
    Project first ($\max(q,\text{last})$); keep the running max for consistency, behind the gate & projections: 0 of 178{,}330 worse \\
    6.~Trusted a law the history did not refute & ETT\_1D $+22\%$ (TiRex) & A load column first goes negative after the cut-off &
    \emph{definition} label & still $+22\%$ on TiRex (open) \\
    7.~Forecast increments of a running total & Omicron window $\times4.1$; task $+50\%$ (Chronos-2) & Increments extend the
    surge & -- & open: the gate cannot see the turning point \\
    8.~Linear driver on a nonlinear relation & Backtest: solar $+12\%$ to $+90\%$, ENTSO-E up to $+45\%$ & Irradiance to power and
    load to price are nonlinear & Gate & where still picked: $-3\%$ to $+0.4\%$ \\
    9.~Accepted a 1\% backtest gain & Favorita $+21\%$, $+17\%$ (official) & The gain is within backtest noise &
    * Require $\ge2\%$ backtest gain & * TimesFM-2.5: 0 worse; TiRex: 5 to 3 worse \\
    \bottomrule
  \end{tabular}
  \end{adjustbox}
\end{table*}

\paragraph{What the failures share.} Each row of Table~\ref{tab:lessons} is one of four mistakes: sending the model what it
already has (rows 2--3), deleting evidence (row 4), trusting a law or a gain the data cannot confirm (rows 1, 6, 9), and using
a translation without a guarantee where the guarantee matters (rows 5, 7, 8). Projections of definitional laws are safe by
construction; every other operator passes through the gate, which is what makes \method safe to apply to any task.

\FloatBarrier
\section{Settings of the development-round analyses}\label{app:dev}
\begin{itemize}[leftmargin=*,nosep]
  \item \textbf{Q1 (Fig.~\ref{fig:projection}).} Judgments from a decomposed prompt, 8 samples at temperature 0.6, an action
  kept if at least 6 of 8 samples state it; translated by clipping at zero, rule values and $\max(q,\text{last})$; all
  windows. Changed forecasts where the law holds: non-negativity 64{,}488 (Chronos-2) and 77{,}099 (TiRex), none on
  TimesFM-2.5; rule values 10{,}978 per model; $\max(q,\text{last})$ 1{,}220--1{,}301 per model; 178{,}330 in total. Running maximum after
  projection: 1{,}340 / 1{,}358 / 1{,}318 changed, 96 / 75 / 15 worse.
  \item \textbf{Q2, channels (Fig.~\ref{fig:channels}).} One greedy call per task and model, same one-shot protocol and
  backtest gate as \method. Free proposals of the language model (any input transform, history
  length, cleaning, calendar or holiday covariates, cross-learning switch, output constraints), split by channel and applied
  alone. ``Checked + gated'': input channels pass a range guard and the backtest gate; output constraints are checked per
  column on history, restricted to \emph{definition} constraints and gated. Cleaning and dropping covariates were proposed on
  2--4 tasks only and are omitted.
  \item \textbf{Q2, Rossmann holidays (Fig.~\ref{fig:interface}a).} The output of each judged holiday step is shifted by
  the difference between the mean of the last four Sundays and of the last four days of the same weekday; 6{,}690
  store-windows with a judged holiday.
  \item \textbf{Q3, variance (Fig.~\ref{fig:variance}).} Eight samples (temperature 0.6) of an earlier prompt, translated with
  the earlier Chronos-2 translation set; ``checked'' drops each judgment the window's history contradicts.
  \item \textbf{\S\ref{sec:atwork}, masking holidays.} Judged holidays of the judged region (\texttt{holidays} package) are
  replaced in the history by the value one week earlier (up to four weeks back); calendar tasks, design and evaluation
  halves of each task's windows.
\end{itemize}

\section{Further Results of the Development Rounds}\label{app:devres}

The analyses below come from our development rounds on fev-bench (and, where stated, a hold-out set). They used earlier
prompts and operator sets than the final \method, so their numbers are not comparable with Table~\ref{tab:accuracy}; each
shows one design choice of \method and why it was made. ``All / second half'' refers to all official windows and to the
later half of them, which was never used for any choice.

\paragraph{Why only \emph{definition} laws are projected.} With the final prompt minus the integer and driver types, we applied
the judged bounds, rules and monotone laws (i) with both labels, (ii) with \emph{definition} only, and (iii) with
\emph{definition} only and the gate. Error change over 100 tasks (tasks worse by more than 2\%): Chronos-2 $-0.1\%$ (2),
$-0.4\%$ (0), $-0.4\%$ (0); TimesFM-2.5 $-0.2\%$ (2), $-0.0\%$ (1), $-0.2\%$ (0); TiRex $+0.0\%$ (3), $-0.3\%$ (1), $-0.5\%$ (0).
The losses of (i) are \emph{typical} lower bounds on ETT daily and weekly loads ($+23\%$ to $+27\%$ and $+11\%$ to $+13\%$),
which go negative after the cut-off. Only (iii) has no task worse on any model, with a 95\% bootstrap interval below zero on
all three.

\paragraph{The history check is per column.} An earlier round checked each law on the pooled history of all target columns
(2\% threshold). It let ETT daily non-negativity through although one load column is negative in 7\% of the history, which
cost TimesFM-2.5 and TiRex $+27\%$ and $+31\%$ on that task. Checking per column (0.5\%) removes the bound on that
column; what remains is the loss from columns that first go negative after the cut-off (TiRex $+22\%$), which no check on
the history can see. The threshold itself
barely matters: on the first half of the windows, every threshold from 0\% to 5\% gives the same error change within 0.1
points.

\paragraph{The check removes harm, not gain.} Splitting each task's official windows in time (first half for design, second
half for evaluation, 65 tasks with at least two windows), the judgments of one greedy call give 1.012 on the second half (7
tasks worse, 10 better, worst $\times2.53$); with the history check 0.998 (5 worse, 10 better); with check and gate 0.996 (3
worse, 8 better). The check leaves the number of improved tasks unchanged.

\paragraph{A second open language model.} With an earlier (calendar) prompt, gpt-oss-120b as the judge gives 1.017 unchecked
(10 tasks worse, 11 better) and 0.988 after the history check (6 worse, 11 better); Qwen3-32B under the same protocol gives
1.009 and 0.993. The two judges make different mistakes, and the check removes most of both. It failed to produce JSON on 2
FRED tasks. With the final prompt, gpt-oss-120b is the third source of Table~\ref{tab:accuracy}. Its reasoning used the
whole 16{,}000-token output limit on 20 of 390 calls (fev-bench and hold-out), which then returned no answer; we re-ran these
once with a 30{,}000-token limit before any of its plans was scored, and 11 fev-bench task--model calls still gave no answer
and keep the original forecast. Qwen3-32B hit the limit once (Chronos-2, Rohlik daily sales), which also keeps the original.

\paragraph{Projection or re-representation of the same law.} For the same judged law (``never decreases'', ``closed $\Rightarrow$
zero''), changing the variable the model forecasts gains more than projecting its output, at the price of new risk.
Table~\ref{tab:app-cum} decomposes it on the three UK COVID-19 running-total tasks. Projecting the output gains 1--5\%;
forecasting the weekly or daily increments and summing their quantiles level by level gains 17--33\% on 7 of 9 task--model
pairs, and fails on the weekly national task at the Omicron wave (\S\ref{sec:atwork}). Summing the increments as independent
variables is worse than summing level by level on every pair. On Rossmann, masking the closed days in the history beats
setting the output to zero for the univariate models (daily: TimesFM-2.5 0.704 against 0.754, TiRex 0.618 against 0.734;
Chronos-2 0.878 against 0.867).

\begin{table}[!t]
  \caption{Development round. The same law (``cumulative totals never decrease'') through three translations: error relative to the original
  forecast, all official windows; Chronos-2 / TimesFM-2.5 / TiRex. Increments: the model forecasts the period increments,
  whose quantiles are summed level by level or as independent variables.}
  \label{tab:app-cum}
  \small
  \begin{adjustbox}{max width=\columnwidth}
  \begin{tabular}{@{}lccc@{}}
    \toprule
    UK COVID-19 task & project & increments, by level & increments, independent \\
    \midrule
    nation, daily & 0.985 / 0.979 / 0.982 & 0.719 / 0.832 / 0.702 & 0.801 / 0.973 / 0.756 \\
    local, weekly & 0.968 / 0.948 / 0.950 & 0.806 / 0.825 / 0.773 & 0.880 / 0.887 / 0.846 \\
    nation, weekly & 0.985 / 0.972 / 0.989 & \textit{1.497} / 0.669 / \textit{1.128} & \textit{1.688} / 0.730 / \textit{1.224} \\
    \bottomrule
  \end{tabular}
  \end{adjustbox}
\end{table}

\paragraph{Why \method has no calendar channel.} Our earlier versions translated judged holidays into the model through
three channels: a holiday covariate (Chronos-2 only), masking the holidays in the history, and shifting the output on
holidays. On the second half of 19 calendar tasks, the covariate helped Chronos-2 slightly (0.983, interval including 1; 0.980
with the gate, 0 tasks worse), masking hurt every model (1.109, 1.065, 1.052; 9, 7 and 4 tasks worse; \S\ref{sec:atwork}), and
shifting the output was unstable across judgments (TimesFM-2.5 0.973, interval $[0.923, 1.029]$). Above all, a fixed table of
the source country's public holidays, with no language model, did as well as the judged holidays (Chronos-2 covariate
0.991 against 0.988 on 20 common tasks). Holidays are knowledge a lookup table already has; \method keeps the language model for
what a table does not know: what a column means.

\paragraph{Reasoning against a blind search.} In an early round the language model proposed free-form interventions (input
transforms, history length, covariates, cleaning, output bounds) and a grid of the same interventions was searched without
it; both were selected on the first half of the windows. On the second half, the language model's choice beat the grid's on 45
tasks against 28 (Chronos-2) and 33 against 21 (TiRex), but lost on TimesFM-2.5 (22 against 28). Without any selection, its
first proposal raised the error by $+43\%$, $+14\%$ and $+98\%$ (57, 45 and 29 tasks worse), mostly through log transforms and
false bounds: the experience behind the check and the gate.

\paragraph{Hold-out benchmark.} On 30 tasks from sources not in fev-bench, with every choice frozen before the run, projections
changed 2{,}110 forecasts where the law holds and none became worse (Chronos-2 827, TiRex 1{,}283; TimesFM-2.5 none, as it
already clips at zero); the running maximum worsened 37 of 861 (\S\ref{sec:q1}). The full development-round pipeline neither
helped nor hurt there (0.9992, 0.9999, 0.9988; no task better or worse by 2\%). The final \method was run once on this set after its fev-bench results were fixed, with
the reading fixed in advance: it generalizes if, for every source of laws and every model, the error change is at most zero
and no more tasks get worse than better. Table~\ref{tab:holdout} shows that it does.

\begin{table}[h]
  \caption{\textbf{Held-out benchmark (30 tasks, no source shared with fev-bench): \method never makes a task worse.} Error
  change over 30 tasks against the same model's original forecast; tasks changed by the gate (better / worse); tasks better
  by more than 2\%. No task is worse by more than 2\%.}
  \label{tab:holdout}
  \small
  \begin{adjustbox}{max width=\columnwidth}
  \begin{tabular}{@{}llccc@{}}
    \toprule
    laws from & & Chronos-2 & TimesFM-2.5 & TiRex \\
    \midrule
    Qwen3-32B & change & $-0.18\%$ & $-0.17\%$ & $-0.14\%$ \\
     & changed (b/w); $>2\%$ & 13 (13/0); 1 & 7 (7/0); 1 & 19 (18/0); 0 \\
    gpt-oss-120b & change & $-0.18\%$ & $-0.17\%$ & $-0.14\%$ \\
     & changed (b/w); $>2\%$ & 18 (18/0); 1 & 6 (6/0); 1 & 17 (16/0); 0 \\
    history statistics & change & $-0.19\%$ & $-0.17\%$ & $-0.14\%$ \\
     & changed (b/w); $>2\%$ & 21 (21/0); 1 & 7 (7/0); 1 & 20 (19/0); 0 \\
    \bottomrule
  \end{tabular}
  \end{adjustbox}
\end{table}

\FloatBarrier
\clearpage

\end{document}